\pdfoutput=1 %

\documentclass[10pt,twocolumn,letterpaper]{article}

\newif\ifarxiv
\arxivtrue
\ifarxiv
  \usepackage[pagenumbers]{cvpr} %
\else
  \usepackage[review]{cvpr}      %
\fi

\usepackage{tikz}
\usetikzlibrary{arrows.meta,calc,positioning}

\usepackage{multirow}

\definecolor{cvprblue}{rgb}{0.21,0.49,0.74}
\usepackage[pagebackref,breaklinks,colorlinks,allcolors=cvprblue]{hyperref}

\def\paperID{*****} %
\def\confName{CVPR}
\def\confYear{2027}

\title{GLANCE: Gaze-Labeling ANalysis of Clinical Encounters}

\ifarxiv
\newcommand{\authorname}[2]{\mbox{#1$^{#2}$}}
\newcommand{\authorblock}{%
  \parbox{0.96\textwidth}{\centering
    \authorname{Zane Durante}{1,*}\quad
    \authorname{Ivan Mateo Alzamora}{2,*}\quad
    \authorname{Marcelo Montero}{2,*}\quad
    \authorname{Juze Zhang}{1}\quad
    \authorname{Ana Gabriela Claros}{2}\quad
    \authorname{Ana Cristina Proaño}{2}\quad
    \authorname{Misk Al Zahidy}{2}\quad
    \authorname{Felipe Larios}{2}\quad
    \authorname{Luis Vilatuna Andrango}{2}\quad
    \authorname{Maria Lizarazo Jimenez}{2}\quad
    \authorname{Esteban Gomez}{2}\quad
    \authorname{Karem Manresa-Cumarin}{2}\quad
    \authorname{María Belén Mateo}{2}\quad
    \authorname{Harjyot Sahni}{3}\quad
    \authorname{Dhanush Ekollu}{4}\quad
    \authorname{Kanishk Choudhary}{1,5,\dagger}\quad
    \authorname{Oscar J. Ponce-Ponte}{2}\quad
    \authorname{David Toro-Tobon}{2}\quad
    \authorname{Li Fei-Fei}{1}\quad \\
    \authorname{Ehsan Adeli}{1}\quad
    \authorname{Juan P. Brito}{2}\quad
    \authorname{Paul Tang}{1}
    \par\vspace{0.8em}
    {\small
    $^{1}$Stanford University\\
    $^{2}$Care and AI Laboratory, Mayo Clinic, Rochester, Minnesota\\
    $^{3}$Duke University\quad
    $^{4}$University of Michigan\quad
    $^{5}$Independent Researcher
    \par\vspace{0.5em}
    $^{*}$Equal contribution\quad
    $^\dagger$Work done partly while interning at Stanford
    \par}
  }%
}
\author{\authorblock}
\fi

\begin{document}
\maketitle
\begin{abstract}
How much of a clinical visit the clinician and patient spend looking at each other is a useful measure of patient-centered communication, but it is usually coded by hand from video.
We present GLANCE (Gaze-Labeling ANalysis of Clinical Encounters), a lightweight pipeline that labels each participant in a recorded encounter as looking at their partner (Gaze) or at a screen (Screen).
GLANCE combines cues from frozen gaze-direction and gaze-target estimators with landmark-based head pose, classifies them with gradient-boosted trees, and smooths the predictions with a hidden Markov model over the joint state of both participants.
On 19 held-out encounters spanning over 17,000 frames that annotators labeled Gaze or Screen, GLANCE reaches Cohen's $\kappa = 0.60$ (84.9\% accuracy) with human annotators.
Our analyses attribute most of this to the gaze-target cues and to temporal smoothing ($\kappa$ falls to 0.36 and 0.49 without them, respectively).
\end{abstract}

\section{Introduction}
\label{sec:intro}

Electronic health records (EHRs) have introduced computer screens as an integral part of clinical encounters, changing how clinicians and patients allocate their visual attention during face-to-face communication.
In video-recorded primary-care visits, physicians spend roughly as much time looking at the computer as at the patient (about 40\% each~\cite{almansour2023evaluation}). While using EHR, it has been found that the moment-to-moment gaze patterns between clinician and patient change~\cite{montague2014dynamic}.
Despite these changes, eye contact remains an important component of nonverbal communication; clinicians signal to patients that they are attentive and listening by looking at the patient~\cite{ruusuvuori2001looking}. Past studies have shown that more screen gaze is associated with lower observer ratings of patient-centered communication~\cite{street2014provider},
and more silence during clinical encounters~\cite{street2018keystrokes}. Understanding how visual attention is distributed between conversational partners and EHR screens is therefore important for studying patient–clinician interactions and evaluating interventions intended to improve clinician presence~\cite{zulman2020practices}.

Despite its clinical importance, measuring gaze behavior still relies heavily on manual video annotation.
Trained coders step through each video and mark when each person looks at the other, at the screen, or elsewhere~\cite{montague2014dynamic,almansour2023evaluation}.
This process is slow, so existing studies are typically limited to tens or at most about a hundred visits~\cite{montague2014dynamic,street2014provider,almansour2023evaluation}, and this coding process has to be repeated for each new study and site.
Prior work towards automating this process has shown that rule-based head orientation from the physician's own webcam can detect screen gaze for the physician alone, and was validated on ten simulated consultations~\cite{helou2021automatic}.
Eye-contact detectors have also been shown to reach expert-level accuracy, but from a camera worn by or pointed at one participant~\cite{chong2020detection,mueller2018robust}.

Recent approaches in computer vision have further advanced multi-person gaze understanding. General gaze-following and mutual-gaze models~\cite{recasens2015where,chong2020detecting,marin2019laeo,ryan2025gazelle} are generally trained on internet images and movies. Existing approaches like Sharingan~\cite{tafasca2024sharingan} predict gaze targets for multiple people simultaneously, while MTGS~\cite{gupta2024mtgs} jointly models temporal gaze following and social gaze behaviors. However, translating such predictions into clinically meaningful partner-versus-screen labels remains challenging in naturalistic room-view recordings, where faces are often small or viewed from the side, camera viewpoints can vary, and EHR screens may be positioned low on desks. This motivates the need for a practical approach that adapts general-purpose gaze perception methods to the specific environmental setups and behavioral labels required in clinical studies.

Towards this end, we propose GLANCE (Gaze-Labeling ANalysis of Clinical Encounters), an automated video annotation pipeline that labels the gaze of two people over time as either looking at the other person (\emph{Gaze}) or at a screen (\emph{Screen}) (Fig.~\ref{fig:pipeline}).
GLANCE is built by leveraging several frozen, off-the-shelf models: face and screen detectors, an appearance-based eye-gaze estimator (L2CS-Net~\cite{abdelrahman2023l2cs}), a gaze-target model (Gaze-LLE~\cite{ryan2025gazelle}), and head pose from face landmarks.
Only two small components of GLANCE are fit to our annotations: a gradient-boosted classifier that maps extracted features to per-frame probabilities, and a hidden Markov model (HMM) over the joint state of both people that smooths these probabilities over time, with a pair term estimated from how often the two people's labels co-occur in our annotations.
Because no perception model is fine-tuned, we are able to train GLANCE from fewer than a hundred annotated encounters.

On 19 encounters held-out from our training set, GLANCE agrees with human annotators at Cohen's $\kappa = 0.60$ (84.9\% accuracy) for Gaze vs.\ Screen classification.
Our ablations show that most of this comes from the gaze-target cues and temporal smoothing ($\kappa = 0.36$ and $0.49$ without them), while per-video calibration showed no measurable gain.
We find that agreement is lowest during gaze transitions ($\kappa = 0.29$).

Our contributions are threefold:
\begin{enumerate}[nosep,leftmargin=*]
    \item We introduce GLANCE, a modular approach to partner-versus-screen gaze classification in clinical encounter videos, combining frozen visual perception models with a small trained classifier and temporal smoothing over both people.
    \item We evaluate our method on recorded clinical encounters using an encounter-level held-out test set and report chance-corrected agreement with human annotations.
    \item We investigate the contributions and limitations of complementary gaze cues, per-video calibration, and joint temporal modeling in the presence of challenging clinical recording conditions.
\end{enumerate}

\section{Methods}
\label{sec:methods}

\begin{figure*}[t]
  \centering
  \input{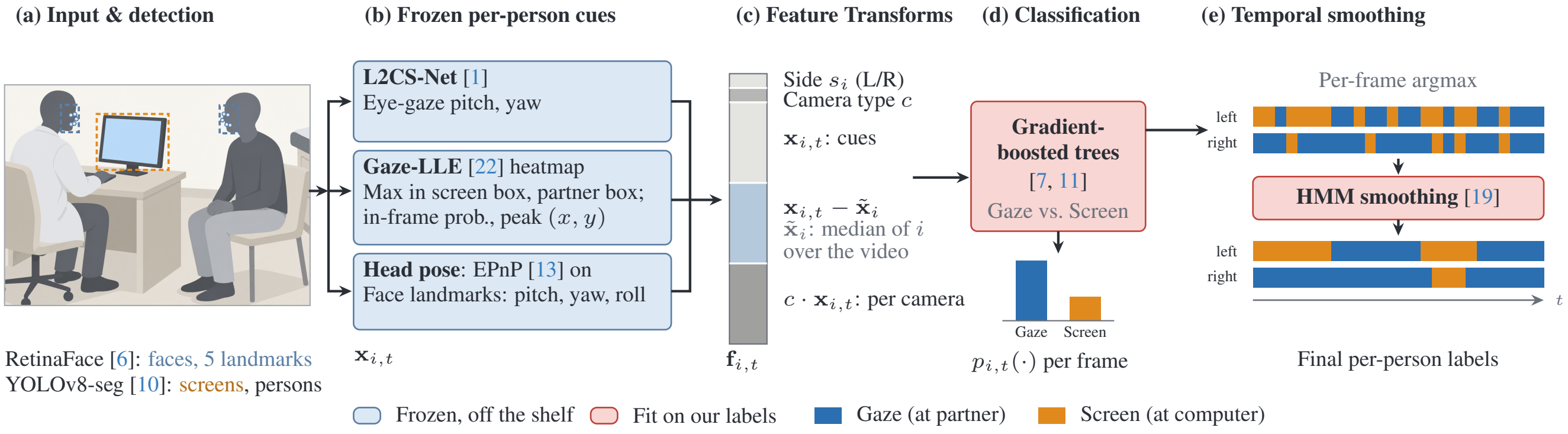}
  \caption{Overview of GLANCE.
  (a)~In each frame, RetinaFace~\cite{deng2020retinaface} detects faces and five landmarks, and YOLOv8-seg~\cite{jocher2023ultralytics} detects screens and people.
  (b)~Frozen models give 13 cues per person $i$. Eye-gaze angles are obtained from L2CS-Net~\cite{abdelrahman2023l2cs}. From Gaze-LLE's~\cite{ryan2025gazelle} outputs, we calculate the heatmap peak inside the screen box and inside the partner's box, the gaze in-frame probability, and the peak gaze location, plus three additional derived scores. Head pose information is obtained from EPnP~\cite{lepetit2009epnp} for facial landmarks.
  (c)~Each cue is kept and also expressed relative to that person's median over the video, giving a label-free calibration for camera placement and posture, and combined with side and camera indicators.
  (d)~Gradient-boosted trees~\cite{friedman2001greedy,ke2017lightgbm} give per-frame Gaze vs.\ Screen probabilities.
  (e)~An HMM~\cite{rabiner1989tutorial} over the joint state of both people, with a learned pair-compatibility term, smooths these over time.
  Only parts (d) and (e) are trained.}
  \label{fig:pipeline}
\end{figure*}

GLANCE is a modular pipeline for classifying gaze behavior in videos of clinical encounters.
Given a recording of a patient--provider interaction, GLANCE labels each of the two people at each annotated time point as looking at the other person (\emph{Gaze}) or at a computer screen (\emph{Screen}).
Time points where a person was labeled as looking at neither target are excluded from training and evaluation.
The pipeline has five stages (Fig.~\ref{fig:pipeline}): detection, frozen per-person cues, feature transforms, a per-frame classifier, and temporal smoothing over both people.
No perception model is fine-tuned on clinical data; only the classifier and the person-pair term of the smoother are fit to our annotations.

\subsection{Detection and Person Slots}
\label{sec:detect}

We process frames using the same cadence as annotation (one time point every $0.67$\,s), though our method is general and can work at any fixed rate.
In each frame, YOLOv8l-seg~\cite{jocher2023ultralytics} detects screens (corresponding to COCO classes \emph{tv}, \emph{laptop}, and \emph{cell phone}) and people, and RetinaFace~\cite{deng2020retinaface} detects faces with five landmarks (two eyes, nose tip, two mouth corners); we keep only faces with confidence above $0.85$.
Faces whose center falls inside a screen box are discarded, since these often include  remote participants shown on the screen.
The two largest remaining faces are assigned to two person slots $i \in \{\mathrm{right}, \mathrm{left}\}$.
If a person is not detected, their features for that frame are missing and are handled natively by the classifier (Sec.~\ref{sec:gbm}).

\subsection{Frozen Per-Person Cues}
\label{sec:cues}

Three frozen models give a 13-dimensional cue vector $\mathbf{x}_{i,t}$ for person $i$ in frame $t$. We describe three feature sets below obtained by different off-the-shelf perception models.

\paragraph{Eye gaze (2 features).}
L2CS-Net~\cite{abdelrahman2023l2cs} (ResNet-50, trained on Gaze360) estimates gaze pitch and yaw for each face, resulting in 2 features per face (vertical and horizontal gaze angles).

\paragraph{Gaze target (8 features).}
Gaze-LLE~\cite{ryan2025gazelle} decodes gaze targets from a frozen DINOv2 ViT-B/14 encoder~\cite{oquab2024dinov2}. Given the frame and the two face boxes, Gaze-LLE gives a heatmap $H_i$ over likely gaze targets and a probability $\pi_i$ that the target is inside the frame.
From these targets we take five cues: the screen score $s^{\mathrm{scr}}_i$, the maximum of $H_i$ inside any screen box; the partner score $s^{\mathrm{prt}}_i$, the maximum of $H_i$ inside the partner's face box or the partner's person box; the in-frame probability $\pi_i$; and the normalized $(x, y)$ location of the peak of the heatmap.
We add three additional cue features derived from them: $s^{\mathrm{scr}}_i - s^{\mathrm{prt}}_i$, $m_i = \max(s^{\mathrm{scr}}_i, s^{\mathrm{prt}}_i)$, and $(1 - \pi_i)(1 - m_i)$, a score associated with looking at neither target.

\paragraph{Head pose (3 features).}
We solve the Perspective-n-Point problem with EPnP~\cite{lepetit2009epnp}, matching the five RetinaFace landmarks to a canonical five-point 3D face model under a pinhole camera with focal length equal to the image width and the principal point at the image center.
The resulting rotation also gives the three Euler angles for head orientation.

\subsection{Feature Transforms}
\label{sec:features}

Gaze estimators carry biases that depend on the person and on where they sit relative to the camera.
We therefore also express each cue relative to that person's median value in the video.
This gives the classifier input for person $i$ in frame $t$ as the 41-dimensional vector:
\begin{equation}
  \mathbf{f}_{i,t} = \bigl[\, s_i,\; c,\; \mathbf{x}_{i,t},\; \mathbf{x}_{i,t} - \tilde{\mathbf{x}}_i,\; c\,\mathbf{x}_{i,t} \,\bigr],
  \label{eq:features}
\end{equation}
where $s_i \in \{0, 1\}$ indicates the person slot (right or left), $c \in \{0, 1\}$ is a camera location indicator for two different camera locations, and $\tilde{\mathbf{x}}_i$ is the per-dimension median of $\mathbf{x}_{i,t}$ over all processed frames of slot $i$ in the video.
We note that the median uses no labels, but it does require the whole recording to compute, thus GLANCE can operate only on recorded visits rather than live video.
All 94 patient encounters, including the 19 test encounters, have $c = 1$; $c = 0$ occurs only in 10 training recordings. Therefore, this study does not test generalization across camera positions.

\subsection{Per-Frame Classifier}
\label{sec:gbm}

 For classification, we use a binary gradient-boosted tree classifier~\cite{friedman2001greedy}. Specifically, we use scikit-learn's histogram-based gradient boosting~\cite{pedregosa2011sklearn}, which is inspired by LightGBM~\cite{ke2017lightgbm}. This model maps $\mathbf{f}_{i,t}$ to probabilities $p_{i,t}(\mathrm{G})$ and $p_{i,t}(\mathrm{S})$.
It is trained on the annotated person-frames labeled Gaze or Screen, with a random 10\% held out for early stopping, which never triggered in the final training run. We use 500 boosting iterations, learning rate $0.04$, L2 regularization $3.0$, and at least 40 samples per leaf.
To counter class imbalance, each sample of class $k$ is weighted by $\rho_k^{-0.7}$, where $\rho_k$ is the training frequency of class $k$.

\subsection{Temporal Smoothing over Both People}
\label{sec:hmm}

Gaze targets often persist for several seconds, but single-frame predictions can be noisy.
To combat this, we smooth these predictions with a hidden Markov model~\cite{rabiner1989tutorial} whose hidden state is the joint label of the two people, $z_t = (z^{\mathrm{L}}_t, z^{\mathrm{R}}_t) \in \{\mathrm{G}, \mathrm{S}\}^2$.

\paragraph{Transitions.}
Each person keeps their label from one time step to the next with probability $0.92$ for Gaze and $0.90$ for Screen.
The joint transition matrix is the Kronecker product $\mathbf{A} \otimes \mathbf{A}$ of the per-person matrix $\mathbf{A}$, so the two people switch independently.

\paragraph{Emissions with a pair term.}
The two people are coupled through the emission score of each joint state,
\begin{equation}
  \psi_t(a, b) \propto p_{\mathrm{L},t}(a)\, p_{\mathrm{R},t}(b)\, \exp\!\bigl(\, C_{ab}\bigr),
  \label{eq:emission}
\end{equation}
where $C_{ab}$ measures how much more often the label pair $(a, b)$ co-occurs in the training annotations than chance.
It is the pointwise mutual information of the left and right labels, estimated with add-one smoothing over training data where both labels are Gaze or Screen, then multiplied by $n_{ab} / (n_{ab} + 16)$, where $n_{ab}$ is the raw count of the pair, and clipped to $[-2, 2]$.

\paragraph{Inference.}
To smooth, we run forward--backward over the sequence of time steps in each video and assign each person the label with the highest posterior marginal at that time point.

\subsection{Dataset and Evaluation}
\label{sec:eval}

\paragraph{Dataset.}
We use 94 recorded patient encounters, split at the encounter level into 75 for training and 19 for testing so that no encounter appears in both. 19 additional recordings without patients were included in the training data and served as the primary data for model development: all development and model design choices were made using only these 19 recordings. The 75 training encounters were used only to fit the final classifier and the pair term, and the 19 test encounters only for the final evaluation.
Encounters were recorded with a portable digital video camera positioned toward the clinician's desk and away from the examination table.
Before any model was trained, two annotators independently coded the same encounters in pilot rounds while refining the scheme; in the final round, mean per-video $\kappa$ was 0.88 (clinician) and 0.84 (patient). They then split the videos for labeling, and the train/test split was drawn later from all labeled encounters.
Each annotation is done every $0.67$\,s and is labeled as either looking at the other person (Gaze), at a screen (Screen), or elsewhere, at other devices, at clinical materials, or as occurring during a physical exam.  These last four are collectively grouped as Neither and excluded from training and from $\kappa$.
The binary training set contains 154{,}914 person-level annotations (99{,}564 Gaze; 55{,}350 Screen), and the test set contains 48{,}710 person-level annotations across 24{,}355 frames.
Of the test decisions, 35{,}176 are Gaze or Screen and 13{,}534 (27.8\%) are Neither.

\paragraph{Metric Choice.}
We primarily report Cohen's $\kappa$~\cite{cohen1960coefficient}, which corrects for chance agreement and is standard in behavioral coding. We also report accuracy for reference. $\kappa$ and accuracy are computed only on test time points whose ground truth is labeled as Gaze or Screen.

\section{Results}
\label{sec:results}

Unless stated otherwise, all reported numbers are on the 19 held-out patient encounters (Sec.~\ref{sec:eval}) on time points whose ground truth is Gaze or Screen.

\subsection{Main Result}
\label{sec:res-main}

\begin{table}[t]
  \centering
  \small
  \setlength{\tabcolsep}{3.5pt}
  \begin{tabular}{@{}lcccc@{}}
    \toprule
    Method & $\kappa$ & Acc. & Rec.\ G & Rec.\ S \\
    \midrule
    Majority (always Gaze)                & 0.00  & 76.8 & 100  & 0    \\
    Gaze-LLE score only       & 0.30  & 74.1 & 81.3 & 50.4 \\
    L2CS-Net gaze only        & 0.10  & 70.7 & 84.8 & 23.8 \\
    Head pose only            & 0.13  & 68.0 & 78.0 & 34.9 \\
    GLANCE per frame (no HMM)             & 0.49  & 80.3 & 83.3 & 70.4 \\
    \textbf{GLANCE (full)}                & \textbf{0.60} & \textbf{84.9} & 87.7 & 75.7 \\
    \bottomrule
  \end{tabular}
  \caption{Gaze vs.\ Screen agreement with human annotation on the 19 held-out encounters (35{,}176 person-level annotations whose ground truth is Gaze or Screen).
  Acc. is accuracy, and Rec.\ G/S is the recall of Gaze and Screen classes (\%).
  }
  \label{tab:main}
\end{table}

Table~\ref{tab:main} summarizes agreement with the human annotation.
GLANCE reaches $\kappa = 0.60$ and 84.9\% accuracy.
Because Gaze is the majority class (76.8\% of test annotations), always predicting Gaze already gives 76.8\% accuracy at $\kappa = 0$. Thus, $\kappa$ is a more informative metric, and by the common Landis--Koch reading~\cite{landis1977measurement} a value of 0.60 lies at the boundary between moderate and substantial agreement.
The strongest single cue, the thresholded Gaze-LLE score, reaches only $\kappa = 0.30$; combining all cues in the classifier raises this to 0.49, and temporal smoothing raises it to 0.60.

\subsection{Ablations}
\label{sec:res-ablation}

\begin{table}[t]
  \centering
  \small
  \setlength{\tabcolsep}{3pt}
  \resizebox{\columnwidth}{!}{%
  \begin{tabular}{@{}lccc@{}}
    \toprule
    Variant & $\kappa$ & $\Delta\kappa$ & 95\% CI \\
    \midrule
    \textbf{GLANCE (full)}                                  & \textbf{0.600} & --- & --- \\
    \midrule
    \multicolumn{4}{@{}l}{\emph{Features (Sec.~\ref{sec:cues}, \ref{sec:features})}} \\
    \quad w/o calibration ($\mathbf{x}-\tilde{\mathbf{x}}$) & 0.644 & $+0.044$ & $[-0.01, +0.14]$ \\
    \quad w/o L2CS-Net eye gaze                             & 0.578 & $-0.022$ & $[-0.08, +0.03]$ \\
    \quad w/o Gaze-LLE cues                                 & 0.363 & $-0.237$ & $[-0.47, -0.07]$ \\
    \quad w/o head pose                                     & 0.611 & $+0.011$ & $[-0.02, +0.05]$ \\
    \midrule
    \multicolumn{4}{@{}l}{\emph{Temporal smoothing (Sec.~\ref{sec:hmm})}} \\
    \quad no smoothing (per-frame)                          & 0.493 & $-0.107$ & $[-0.21, -0.02]$ \\
    \quad independent HMMs (no pair term)                   & 0.552 & $-0.048$ & $[-0.13, +0.02]$ \\
    \bottomrule
  \end{tabular}}
  \caption{Ablations on the 19 held-out encounters.
  Feature rows remove one component and retrain the classifier; smoothing rows reuse the full model's classifier.
  $\Delta\kappa$ is relative to the full model, whose $\kappa$ has a 95\% CI of $[0.43, 0.70]$.
  Intervals for $\Delta\kappa$ come from 2{,}000 bootstrap resamples of the encounters.}
  \label{tab:ablation}
\end{table}

Table~\ref{tab:ablation} removes one component at a time; its intervals resample the 19 encounters rather than individual frames.

\noindent \emph{Calibration.}
Interestingly, removing the per-video median calibration did not lower $\kappa$ (it rose by 0.044, with an interval that includes zero), so we find no evidence that it helps on these encounters.
We keep this calibration term in the reported model because that configuration was fixed before this evaluation, and we do not select variants based on the test set performance.

\noindent \emph{Cues.}
Removing the Gaze-LLE cues has by far the largest effect: $\kappa$ falls by 0.237, the only cue removal whose interval excludes zero.
Removing L2CS-Net lowers $\kappa$ by 0.022 and removing head pose raises it by 0.011; both intervals include zero.
A likely reason for the strong performance of Gaze-LLE features is that its gaze heatmap gives a direct source of evidence for ``screen'' versus ``partner''.

\noindent \emph{Smoothing.}
Replacing the HMM with per-frame predictions lowers $\kappa$ by 0.107, and the HMM reduces errors on 15 of the 19 encounters.
Decoupling the two people (no pair term) lowers $\kappa$ by 0.048, but this interval includes zero and the gain is not consistent: the pair term reduces errors on 10 encounters and increases them on 7, with 2 tied.

\subsection{Breakdowns}
\label{sec:res-breakdown}

\paragraph{Gaze transitions.}
We call a time point \emph{stable} if the same person has the same label at the previous and next time steps, and a \emph{transition} otherwise.
On stable time points, which make up 86.7\% of the test annotations, GLANCE reaches $\kappa = 0.65$; on transition time points it reaches only $\kappa = 0.29$.
Many transition errors are off by a single time step (53.0\% of transition errors are corrected by allowing $\pm 1$ time step, or $\pm 0.67$\,s, of tolerance), which is within the timing uncertainty of a human coder marking where a glance begins.
Transitions do not account for most errors, however: their error rate is about twice that of stable time points (27.0\% vs.\ 13.2\%), but they hold only 23.7\% of all errors.

\paragraph{Time points with neither target.}
GLANCE is trained and evaluated on Gaze vs.\ Screen only (Sec.~\ref{sec:eval}).
In deployment, time points where a person looks elsewhere (at papers, other devices, or during a physical exam) still occur, 27.8\% of the annotated test labels.
The binary model cannot output Neither; it labels 53.2\% of these time points as Gaze and 46.8\% as Screen.

\subsection{Visit-Level Screen Time}
\label{sec:res-visit}

Clinical studies usually report how much of a visit each person spends looking at the screen~\cite{street2014provider,almansour2023evaluation}.
Aggregated per person and encounter, GLANCE's screen share differs from the annotated one by 17.1 percentage points on average (Pearson $r = 0.63$ over 38 person--encounter pairs; always predicting Gaze gives 22.0 points), and it overestimates screen time on average ($+11.7$ points).
However, most of this error comes from a small number of encounters. Four encounters with an error above 50 points have only 9.0\% of test annotations but contain 31.1\% of all errors. Nearly all of these errors are false Screen labels. These results show that visit-level estimates still require human review.

\section{Discussion}
\label{sec:discussion}

GLANCE is an initial step toward automating how clinician and patient gaze is coded in recorded visits. In this section, we summarize what improved agreement with human labels, what did not, and where the pipeline still fails.

\paragraph{What improves agreement with human labels?}
GLANCE fine-tunes none of its perception models, yet reaches $\kappa = 0.60$ on encounters it never saw.
Two components carry most of the performance (Table~\ref{tab:ablation}).
Specifically, the Gaze-LLE features matter most ($\Delta\kappa = -0.237$ when removed), and the HMM temporal smoothing comes second ($\Delta\kappa = -0.107$).  Gaze-LLE provides rich multidimensional features for gaze understanding, and HMM helps performance since gaze targets persist for seconds while predictions from the frozen models can be noisy between frames.
The per-video median calibration, designed to remove person- and camera-dependent offsets without labels, showed no measurable gain on these encounters (Sec.~\ref{sec:res-ablation}), and did not improve performance.
Adapting GLANCE to a new clinic may require refitting only the small classifier and pair term rather than collecting enough data to fine-tune a gaze network; testing GLANCE at a new site is future work.
\looseness=-1 %

\paragraph{Where GLANCE fails.}
In our analysis, we see three failure modes for GLANCE.
\emph{(1) Sustained false Screen labels:} 62.5\% of errors are false Screen labels, and four encounters with long consecutive series of these errors contribute to 31.1\% of all errors (Sec.~\ref{sec:res-visit}).
\emph{(2) Transitions:} the error rate is about twice as high on time points where a person's gaze changes (Sec.~\ref{sec:res-breakdown}). The ground truth label depends on exactly when the coder decided gaze began or ended, and these account for 23.7\% of all errors.
\emph{(3) Detection and assignment:} our pipeline relies on an accurate face detection step, so a missed face detection removes most cues for that frame. Additionally, if one person is not detected, the other person's cues can be placed in the wrong slot for those frames.

\paragraph{Limitations.}
Our current implementation of GLANCE calibrates against each person's median over the whole recording, so it can only run on pre-recorded visits and not live video. However, our analysis shows that these median values are not helpful for improving performance and can be dropped, though a live version would also need causal (forward-only) smoothing in place of forward--backward.
GLANCE only labels Gaze vs.\ Screen, and time points where a person looks at neither target are excluded from training and evaluation (Sec.~\ref{sec:res-breakdown}).
The data come from a single health system, camera placements are similar across encounters, and our held-out test set contains 19 encounters. Our pipeline also assigns person slots as left vs right in the frame rather than assigning clinician and patient roles.
\ifarxiv
The study was conducted under Mayo Clinic IRB protocol 25-007747 and uses previously collected recordings from approved Mayo Clinic studies, including protocols 19-007377 and 24-012956.
Participants in the source studies consented to future research use of their recordings, and the original SDM4AFib trial obtained written informed consent for audiovisual or audio recording of clinical encounters.
\fi
The 19 recordings without patients were contributed by study co-authors and were not part of the source trial, and no new patient--clinician encounters were recorded for this study.
Patient privacy prevents releasing the videos, which limits reproducibility; we plan to release the study code, the annotation tool, and associated metadata upon acceptance of~the~paper.

\section{Conclusion}
\label{sec:conclusion}

GLANCE labels whether the clinician and the patient in a recorded encounter are looking at each other or at a screen, using frozen gaze models, a label-free per-video calibration, a small classifier, and joint temporal smoothing.
On held-out encounters it agrees with human annotators at $\kappa = 0.60$, with most of that agreement coming from the gaze-target cues and temporal smoothing and no measurable gain from calibration.
Agreement is lowest at gaze transitions, and sustained false Screen labels still limit visit-level screen-time estimates without human review.
Future work includes reducing the prevalence of sustained errors, extending the model to also predict Neither, an online version for live use, and evaluation at new clinical sites.

\section*{AI Usage Statement}
We used Generative AI tools to assist in authoring this work, including Claude, ChatGPT, and Gemini.  Models were used to draft sections, suggest revisions, and create tables and figures.  For our method, we used Claude Code to assist in technical implementation of our method, writing code for testing and evaluation, and debugging by using non-patient videos.
{
    \small
    \bibliographystyle{ieeenat_fullname}
    \bibliography{main}
}

\end{document}